\documentclass[conference]{IEEEtran}
\IEEEoverridecommandlockouts
\usepackage{cite}
\usepackage{amsmath,amssymb,amsfonts}
\usepackage{algorithmic}
\usepackage{graphicx}
\usepackage{textcomp}
\usepackage{xcolor}
\usepackage{booktabs} 
\usepackage{multirow} 
\usepackage{url}
\usepackage[a4paper, total={184mm,239mm}]{geometry}
\def\BibTeX{{\rm B\kern-.05em{\sc i\kern-.025em b}\kern-.08em
    T\kern-.1667em\lower.7ex\hbox{E}\kern-.125emX}}
\begin{document}

\title{Trailblazer: Speculative Trajectory Decoding for Faster Autoregressive Driving VLAs}


\author{
    Haibo Hu$^{1,*}$\quad
    Lianming Huang$^{1,*}$\quad
    Qiao Li$^{2,\dagger}$\quad
    Chun Jason Xue$^{2}$ \\
    $^{1}$City University of Hong Kong\\
    $^{2}$Mohamed bin Zayed University of Artificial Intelligence
}
\maketitle
\begingroup
\renewcommand{\thefootnote}{\fnsymbol{footnote}}
\footnotetext[1]{Equal contribution.}
\footnotetext[2]{Corresponding author: qiaoli045@gmail.com}
\endgroup

\begin{abstract}
Autoregressive vision-language-action (VLA) models enable expressive trajectory planning for autonomous driving. However, sequential action-token generation introduces substantial inference latency. Our observations reveal opportunities for acceleration: near-term waypoints admit inexpensive motion-based approximation, while lightweight contextual prediction and conversion from action tokens to physical coordinates incur little overhead. Motivated by these findings, this paper proposes Trailblazer, a speculative decoding framework in which a lightweight draft acts as a trailblazer, charting a candidate trajectory for the frozen autoregressive driving VLA to verify and complete. A compact draft head reuses multimodal prefill features and ego-motion inputs, combining a kinematic prior with learned coordinate residuals to predict all waypoints jointly. The head is supervised by trajectories generated through the frozen target's per-step Top-1 token selection, encouraging agreement with its planning behavior. The target evaluates the proposal in a single parallel verification pass, and geometric comparison in metric waypoint space determines the longest acceptable prefix. The target then completes the remaining trajectory without further drafting. Experiments on nuScenes achieve $2.17\times$ and $2.89\times$ decoding speedups on OpenDriveVLA-0.5B and the Qwen3-VL-4B driving policy trained with R\&B-EnCoRe (trajectory-only), respectively. End-to-end speedups are $1.65\times$ and $2.73\times$, with small changes in waypoint L2 error and collision rate. our code is here https://github.com/DanileHaibo/Trailblazer-AD
\end{abstract}

\begin{IEEEkeywords}
Vision Language Action, Autonomous Driving.  
\end{IEEEkeywords}

\section{Introduction}
\begin{figure}[t]
  \centering
  \includegraphics[width=0.5\textwidth, trim=0cm 0cm 0cm 0cm, clip]{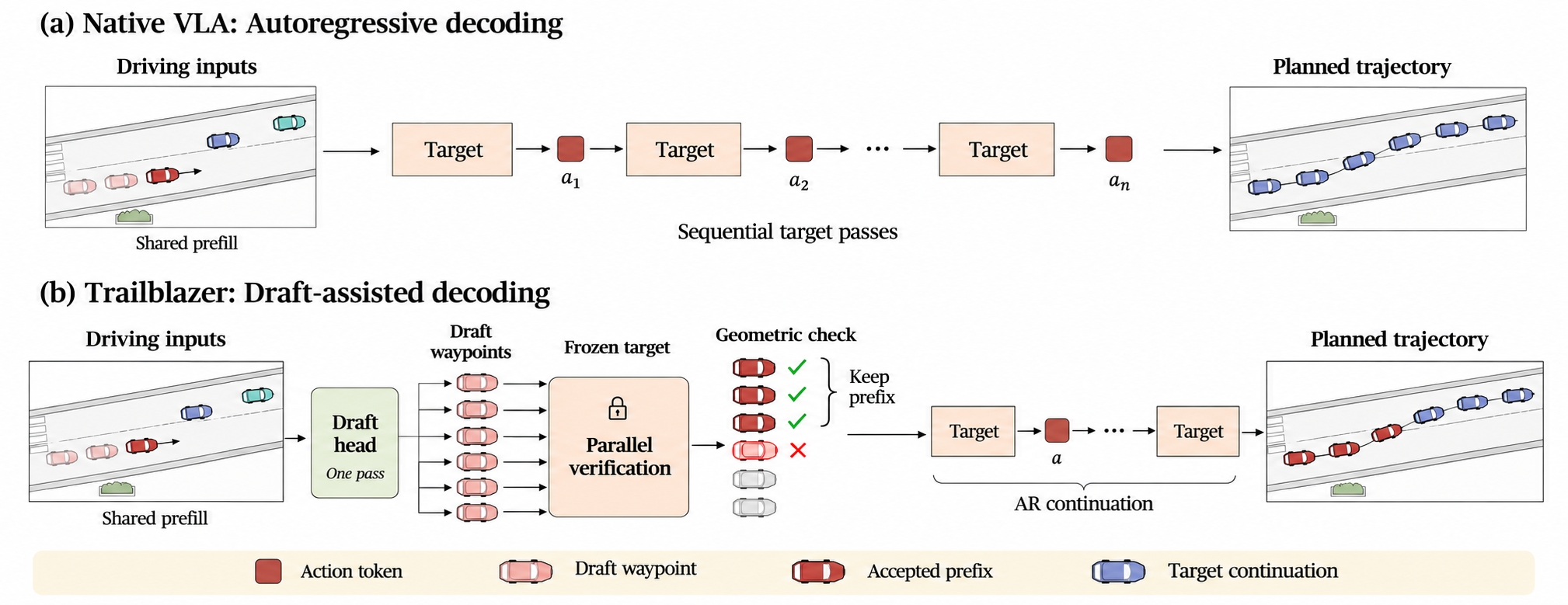}
\caption{Comparison of native VLA decoding and Trailblazer after shared multimodal prefill. }
\label{fig:dac_intro}
\end{figure}

Vision-language-action (VLA) models integrate visual observations and language instructions for trajectory planning~\cite{shao2024lmdrive,fu2025orion}. In autoregressive driving VLAs, however, sequential action-token generation remains a central barrier to efficient on-vehicle deployment. As illustrated in Figure~\ref{fig:dac_intro}(a), generating a complete trajectory requires repeated target-model forward passes, increasing planning latency and delaying responses to changing traffic conditions~\cite{tian2025drivevlm}. Existing acceleration techniques include action-token compression, early exiting, and block-parallel generation~\cite{pertsch2025fast,navee,zhang2026fastddrive}. These techniques reduce token counts, lower per-step computation, or introduce parallelism within output blocks, but do not generally eliminate the serial bottleneck while keeping the pretrained autoregressive planner unchanged. Token compression and early exiting retain sequential dependencies between decoding steps, whereas parallel-generation approaches can require changes to the decoding architecture or training objective. Such modifications can alter the original conditional action distribution and potentially affect pretrained planning capabilities. Since predicted trajectories directly determine vehicle motion, acceleration must preserve both trajectory quality and consistent planning behavior. Reducing autoregressive inference latency while retaining the original planner's capabilities therefore remains a central challenge for driving VLAs.

Speculative decoding accelerates autoregressive generation by combining inexpensive candidate drafting with parallel target verification, allowing multiple tokens to be accepted within a single target forward pass~\cite{leviathan2023speculative,cai2024medusa,liu2026boosting}. Recent work extends this principle to robotic VLAs: Spec-VLA relaxes acceptance according to the distances represented by action tokens~\cite{wang2025specvla}, while KERV incorporates kinematic error compensation and adaptive acceptance thresholds~\cite{zheng2026kerv}. These methods target robotic control and do not explicitly exploit the temporal predictability and planar waypoint structure of autonomous driving. 

To adapt speculative decoding to autonomous driving, we examine how trajectory predictability and geometry support efficient drafting and verification. Our experiments show that inexpensive motion extrapolation approaches VLA accuracy at short horizons but falls behind later, suggesting an opportunity to avoid costly autoregressive decoding for near-term waypoints. One-shot waypoint prediction and conversion of parallel target outputs into physical $(x,y)$ coordinates also incur little overhead, enabling inexpensive proposals and geometric comparisons. These observations favor parallel verification and longest-prefix acceptance, but present two challenges. First, the draft must agree closely with the target at minimal computational cost, especially at early waypoints where a mismatch terminates prefix acceptance. Low ground-truth error does not guarantee this agreement, while additional scene processing or complex drafting can offset the savings. Second, acceptance and continuation must accommodate short trajectories with uneven prediction difficulty. Exact token matching can reject geometrically similar proposals, whereas overly permissive acceptance can alter planning behavior. Repeated speculation on less predictable later waypoints may also add cost without advancing generation.

To address these challenges, we propose \textbf{Trailblazer}, a speculative decoding framework for accelerating autoregressive driving VLAs. First, we introduce a lightweight draft head that reuses multimodal prefill features and ego-motion inputs, supervised by trajectories generated through the frozen target's top-1 token selection at each decoding step. Second, we relax prefix acceptance through inexpensive comparisons in metric trajectory space. Third, we adopt a single speculative verification stage followed by target continuation. The target verifies the proposed sequence once, retains the accepted prefix, and completes the remaining trajectory autoregressively, as shown in Figure~\ref{fig:dac_intro}(b). Our main contributions are as follows:

\begin{itemize}
\item We propose a lightweight trajectory draft head that reuses existing VLA computation and learns from target-generated trajectories, encouraging prediction agreement while keeping the target backbone frozen.
\item We develop a decoding scheme that combines single-stage speculative verification, geometric prefix acceptance, and target continuation to exploit the varying predictability of driving waypoints.
\item We evaluate Trailblazer on R\&B-EnCoRe and OpenDriveVLA using nuScenes, achieving over $2.0\times$ speedups in trajectory decoding while maintaining stable L2 and collision scores.
\end{itemize}

\section{Related Work}

\subsection{Autoregressive Vision-Language-Action Models for Autonomous Driving}

ModeSeq~\cite{zhou2025modeseq} and BehaviorGPT~\cite{zhou2024behaviorgpt} demonstrate the value of autoregressive dependency modeling through sequential trajectory-mode generation and next-patch motion prediction, respectively. Meanwhile, driving VLAs incorporate pretrained visual-language knowledge to connect scene understanding, language reasoning, and trajectory planning~\cite{shao2024lmdrive,tian2025drivevlm,fu2025orion}. Autoregressive driving VLAs combine these complementary strengths by generating reasoning and action sequences conditioned on multimodal observations and preceding outputs. OpenDriveVLA~\cite{zhou2025opendrivevla} integrates visual-language alignment with autoregressive agent--environment--ego interaction modeling. R\&B-EnCoRe~\cite{ganai2026rnbencore} uses importance-weighted self-refinement of embodied reasoning traces; its autonomous-driving instantiation fine-tunes Qwen3-VL-4B to generate reasoning and future ego trajectories. These approaches demonstrate the potential of combining contextual understanding with conditional action generation within a shared modeling framework. However, sequential decoding requires repeated evaluations of large Transformer decoders, introducing substantial inference overhead. Accelerating this process while retaining the models' reasoning and planning capabilities is therefore a promising direction for efficient autonomous driving.

\subsection{Speculative Decoding for Vision-Language-Action Models}

Speculative decoding accelerates autoregressive generation through inexpensive drafting and parallel target verification~\cite{leviathan2023speculative}. Extensions to robotic VLAs increasingly incorporate physical action semantics. Spec-VLA~\cite{wang2025specvla} tolerates differences between discretized action tokens, while KERV~\cite{zheng2026kerv} introduces kinematic error compensation and adaptive acceptance thresholds. HeiSD~\cite{zheng2026heisd} uses kinematic information to select between learned drafting and trajectory retrieval. WA-SpecDec~\cite{wen2026waspecdec} incorporates physical scene information into shared prefill representations through a world-aware module and target adaptation. For diffusion-based VLAs, Realtime-VLA FLASH~\cite{niu2026realtimeflash} drafts continuous action chunks, verifies them in parallel using an action expert, and accepts prefixes through continuous-action distance checks. In autonomous driving, FlashDrive~\cite{li2026flashdrive} applies parallel drafting to structured reasoning tokens, while Fast-dDrive~\cite{zhang2026fastddrive} jointly trains autoregressive and masked-diffusion generation to enable self-speculative decoding over structured outputs. These approaches explore relaxed acceptance, physical conditioning, and parallel drafting across different generation architectures. Trailblazer further exploits the short trajectory horizon and near-term predictability of driving VLAs, integrating the draft as a lightweight proposal mechanism within the existing inference pipeline. The frozen VLA remains the core planner, using its full pretrained capacity to verify proposals and complete the trajectory.

\section{Motivation}
\begin{figure}[t]
  \centering
  \includegraphics[width=0.5\textwidth, trim=0 0cm 0cm 0cm, clip]{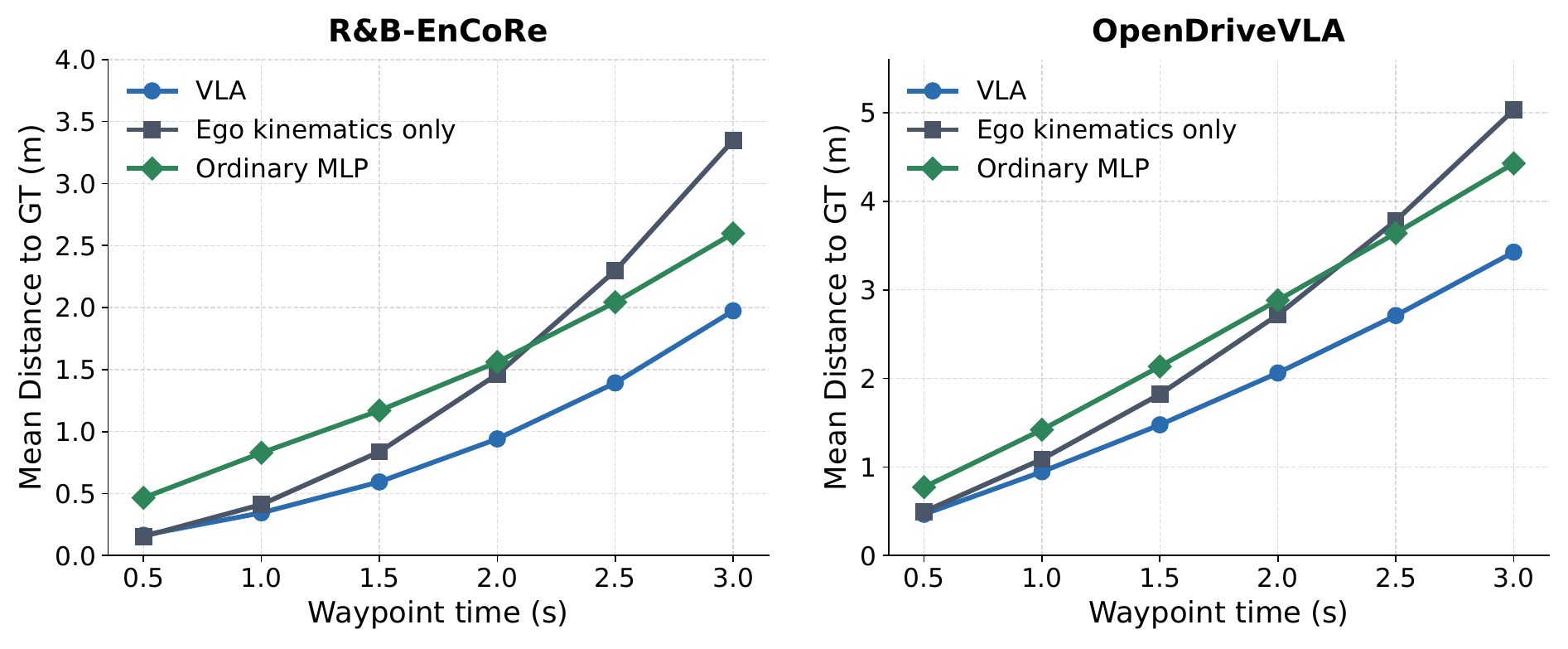}
\caption{Mean waypoint distance to ground truth on 1,000 nuScenes validation frames for R\&B-EnCoRe (left) and OpenDriveVLA (right).}
\label{fig:vs}
\end{figure}

\begin{table}[t]
\centering
\caption{Cost of obtaining Euclidean waypoints after one parallel teacher-forced pass over K=6 draft points, versus a one-shot MLP that
    emits all $K$ points}
\label{tab:motivation-xy-cost}
\small
\setlength{\tabcolsep}{4pt}
\resizebox{0.5\textwidth}{!}{%
\begin{tabular}{lcccc}
\toprule
Model & $K$ & Parallel forward & Token${}\to(x,y)$ & One-shot MLP\\
\midrule
R\&B-EnCoRe            & 6 & 39.75\,ms & 0.83\,ms & 1.25\,ms \\
OpenDriveVLA     & 6 & 22.70\,ms & 0.05\,ms & 0.99\,ms\\
\bottomrule
\end{tabular}
}
\end{table}

\subsection{Near-Term Waypoint Predictability}
\label{sec:motivation_predictability}
\begin{figure*}[!t]
\centering
\includegraphics[width=0.95\textwidth, trim=0 3cm 0cm 3cm, clip]{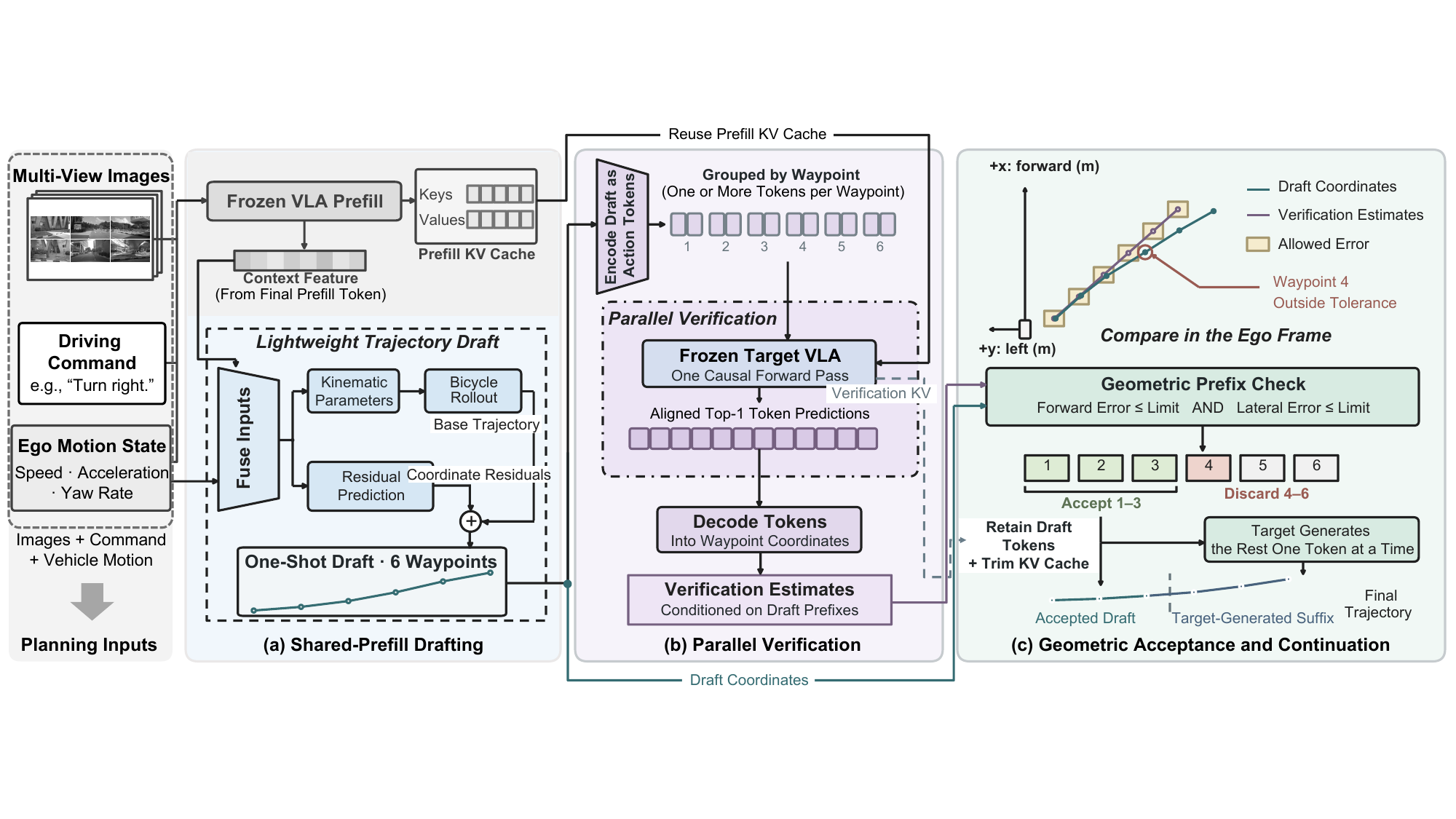}
\vspace{-9pt}
\caption{Overview of Trailblazer: (a) a lightweight head reuses prefill features and ego state to draft six waypoints; (b) the frozen target verifies them in one parallel pass; (c) geometric acceptance retains the longest acceptable prefix, followed by autoregressive target continuation.}
\label{fig:overview}
\end{figure*}

Figure~\ref{fig:vs} compares original autoregressive R\&B-EnCoRe/OpenDriveVLA decoding~\cite{ganai2026rnbencore,zhou2025opendrivevla}, kinematic ego-state extrapolation~\cite{kong2015kinematic}, and a diagnostic one-shot MLP mapping frozen prefill features to waypoints~\cite{fu2025orion} on nuScenes validation frames~\cite{nuscenes}. At each future timestamp, we compute the Euclidean distance between predicted and ground-truth waypoints, then average across frames only. This per-waypoint L2 measures spatial displacement at that specific timestamp, rather than averaging errors over earlier waypoints; consequently, larger late-horizon deviations are not diluted by smaller early-horizon errors. For OpenDriveVLA, ego extrapolation and the VLA both yield approximately $0.5$\,m at $0.5$\,s, but reach $5.0$ and $3.4$\,m at $3.0$\,s, respectively. Thus, ego motion approximates near-term waypoints, while later predictions increasingly require contextual decisions. The less accurate MLP follows the VLA's horizon-wise error trend, supporting lightweight contextual prediction. Combining motion priors and shared prefill features therefore offers an opportunity to reduce autoregressive planning computation and latency.

\subsection{Low Overhead of Prediction and Geometric Evaluation}
\label{sec:motivation_overhead}
Table~\ref{tab:motivation-xy-cost} shows that a one-shot MLP predicts six waypoints in $1.25$\,ms for R\&B-EnCoRe and $0.99$\,ms for OpenDriveVLA, versus $39.75$ and $22.70$\,ms for parallel target evaluation. Reusing existing prefill features avoids a separate visual encoder and repeated prefill. Unlike seven-dimensional manipulation actions comprising translation, rotation, and gripper control~\cite{wang2025specvla}, driving waypoints are planar $(x,y)$ positions in meters. Converting parallel target predictions into these coordinates costs only $0.83$ and $0.05$\,ms, respectively, enabling inexpensive longitudinal and lateral agreement checks in a shared ego frame.

\section{Method}
\subsection{System Overview}
\label{sec:overview}

Our goal is to reduce the end-to-end latency of autoregressive driving VLAs while maintaining trajectory accuracy. As illustrated in Figure~\ref{fig:overview}, Trailblazer augments a frozen target VLA with a lightweight trajectory head and reuses its multimodal prefill. Given the planning input $S=(I,c,e)$, consisting of multi-view images, a driving command, and ego-motion features, the system generates the final trajectory $\mathrm{traj}_s$ through drafting, parallel verification, and target continuation.

The end-to-end latency is decomposed as
\begin{equation}
T_s=T_p+T_d+T_v+T_r,
\label{eq:latency}
\end{equation}
where $T_p$, $T_d$, $T_v$, and $T_r$ denote the costs of multimodal prefill, trajectory drafting, parallel verification, and target continuation, respectively.

We formulate the overall objective as
\begin{equation}
\boxed{
\left(T_s,\mathrm{L2}_s\right)_{min}
=
\mathcal{F}\left(I,c,e;\phi,\tau\right)->\mathrm{traj}
}
\label{eq:objective}
\end{equation}
Here, $\phi$ denotes the draft-head parameters, $\tau$ denotes the geometric acceptance thresholds, and $\mathrm{traj}$ is the predicted trajectory. Equation~\eqref{eq:objective} captures our two objectives: reducing inference latency while minimizing the L2 error of the resulting trajectory. Trailblazer comprises three components:

\textbf{Shared-Prefill Kinematic Drafting.}
A lightweight head combines shared prefill features and ego motion to predict six waypoints through a kinematic prior and learned residuals. Supervision from the frozen target's greedy (Top-1) outputs encourages target agreement with low drafting cost $T_d$.

\textbf{Parallel Verification and Geometric Prefix Acceptance.}
The target evaluates draft tokens in one causal pass using the prefill KV cache. Predictions are decoded into waypoints and compared with the draft using longitudinal and lateral tolerances. Acceptance stops at the first failed or invalid waypoint, with these operations forming $T_v$.

\textbf{Target Continuation from the Accepted Prefix.}
We retain accepted draft tokens and trim the KV cache to their boundary. The target completes the remaining trajectory autoregressively without further speculative rounds, reducing the remaining generation cost $T_r$.
\begin{figure}
    \centering
    \includegraphics[width=0.9\linewidth, trim=0cm 0cm 0cm 0cm, clip]{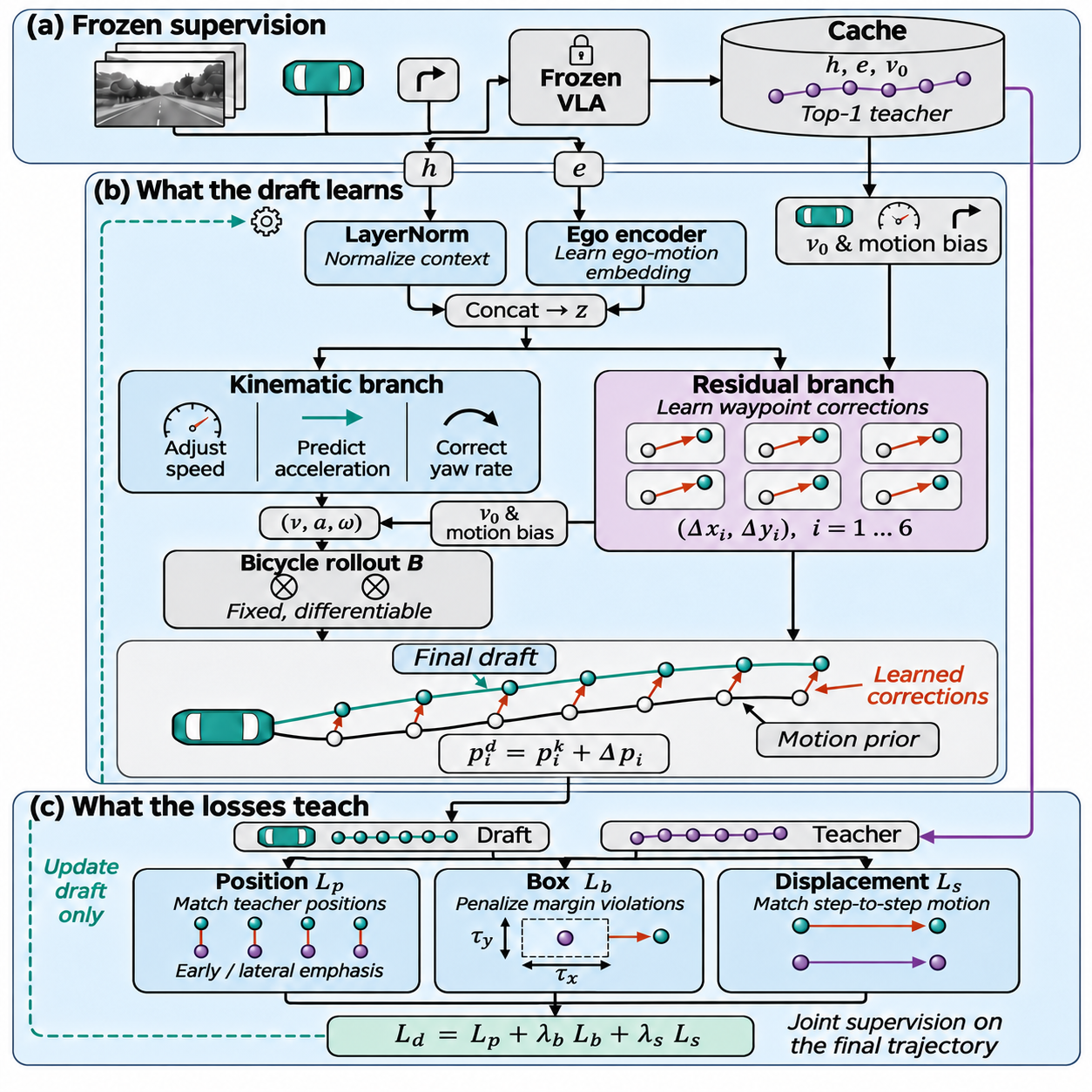}
    \caption{Shared-prefill kinematic draft training.
(a) A frozen VLA provides cached features and greedy trajectory labels.
(b) Kinematic rollout and residual prediction jointly produce the draft.
(c) Position, box, and displacement losses provide teacher-aligned
supervision, updating only the draft head.}
\label{fig:draft_training}
\end{figure}
\subsection{Shared-Prefill Kinematic Drafting}
\label{sec:drafting}
We construct a lightweight draft head combining an ego-motion prior with contextual refinement. As shown in Figure~\ref{fig:draft_training}(a), we cache the frozen target VLA's last-layer hidden state at the final prefill token, $h$, and its greedy trajectory, $\mathrm{traj}_{t}$, together with ego features $e$ and current speed $v_0$. Greedy decoding selects the highest-probability (Top-1) token at each step, conditioned on the input and preceding tokens. These cached trajectories provide supervision aligned with the target's planning behavior, allowing training to update only the draft parameters $\phi$ without repeatedly running the VLA.

As shown in Figure~\ref{fig:draft_training}(b), the draft fuses the target's contextual representation with encoded ego-motion features:
\begin{equation}
z=\mathrm{LN}(h)\oplus E_{\phi}(e),
\label{eq:draft_fusion}
\end{equation}
where $E_{\phi}$ encodes ego features and $\oplus$ denotes concatenation. Two trainable branches process the fused features. The kinematic branch adjusts the measured speed $v_0$ and predicts acceleration and a yaw-rate correction. Combining this correction with a motion bias from the driving command, curvature, and measured yaw rate yields the rollout parameters $(v,a,\omega)$. The residual branch predicts coordinate corrections, producing the final draft:
\begin{equation}
\begin{aligned}
\mathrm{traj}_{k} &= B(v,a,\omega),&
\mathrm{traj}_{d} = \mathrm{traj}_{k}+R_{\phi}(z)
\end{aligned}
\label{eq:kinematic_draft}
\end{equation}
where $B$ is a differentiable bicycle-model rollout with no trainable parameters. It supplies a motion prior, while $R_{\phi}$ provides contextual refinement. All $H$ waypoints are predicted jointly as absolute coordinates in the ego frame.

Figure~\ref{fig:draft_training}(c) illustrates three complementary training objectives. The position loss $\mathcal{L}_{p}$ applies weighted Smooth L1 regression, emphasizing earlier waypoints and lateral errors because early rejection limits prefix acceptance. The box loss $\mathcal{L}_{b}$ penalizes coordinate errors beyond the longitudinal and lateral margins $(\tau_x,\tau_y)$ around teacher waypoints. The displacement loss $\mathcal{L}_{s}$ matches adjacent waypoint differences to preserve the teacher's local motion progression. The overall objective is
\begin{equation}
\mathcal{L}_{d}
=
\mathcal{L}_{p}
+\lambda_b\mathcal{L}_{b}
+\lambda_s\mathcal{L}_{s},
\label{eq:draft_loss}
\end{equation}
where $\lambda_b$ and $\lambda_s$ balance the objectives. The dashed update path indicates that only the draft head is trained, while the target VLA remains frozen.

At inference, the draft reuses the target's prefill features to generate all waypoints in one head evaluation, keeping $T_d$ low. Teacher supervision encourages early geometric agreement, aiming to increase the accepted prefix length $\ell$ and reduce $T_r$. Subsequent verification compares the proposal with draft-conditioned target estimates to determine which waypoints are retained.
\begin{table*}[t]
\centering
\caption{nuScenes val open-loop planning, latency, and draft-head size ($\tilde{m}$ means million).}
\label{tab:main-nusc}
\setlength{\tabcolsep}{2.6pt}
\renewcommand{\arraystretch}{1.05}
\resizebox{\textwidth}{!}{%
\begin{tabular}{l|cccc cccc|cc cc|cc}
\toprule
\multirow{2}{*}{Method} &
\multicolumn{4}{c}{L2 (m) $\downarrow$} &
\multicolumn{4}{c}{Col. (\%) $\downarrow$} &
\multicolumn{2}{c}{Latency (ms) $\downarrow$} &
\multicolumn{2}{c}{Speedup $\uparrow$} &
\multirow{2}{*}{LLM} &
\multirow{2}{*}{Draft Params} \\
\cmidrule(lr){2-5}
\cmidrule(lr){6-9}
\cmidrule(lr){10-11}
\cmidrule(lr){12-13}
& 1s & 2s & 3s & Avg.
& 1s & 2s & 3s & Avg.
& E2E & Dec.
& E2E & Dec.
& & \\
\midrule
ST-P3~\cite{stp3}
  & 1.33 & 2.11 & 2.90 & 2.11
  & 0.23 & 0.62 & 1.27 & 0.71
  & -- & -- & -- & --
  & -- & -- \\
UniAD~\cite{uniad}
  & 0.44 & 0.67 & 0.96 & 0.69
  & 0.04 & 0.08 & 0.23 & 0.12
  & -- & -- & -- & --
  & -- & -- \\
OpenEMMA~\cite{openemma}
  & 1.45 & 3.21 & 3.76 & 2.81
  & -- & -- & -- & --
  & -- & -- & -- & --
  & Qwen2-VL-7B & -- \\
\midrule
OpenDriveVLA~\cite{zhou2025opendrivevla}
  & 0.15 & 0.32 & 0.57 & 0.35
  & 0.02 & 0.08 & 0.27 & 0.12
  & 1640 & 1194 & 1.00$\times$ & 1.00$\times$
  & Qwen2.5-0.5B & -- \\
OpenDriveVLA + Trailblazer
  & 0.18 & 0.34 & 0.58 & 0.37
  & 0.05 & 0.09 & 0.28 & 0.14
  & 996 & 525 & \textbf{1.64$\times$} & \textbf{2.27$\times$}
  & Qwen2.5-0.5B & \textbf{$0.78\tilde{m}$} \\
\midrule
R\&B-EnCoRe (traj-only)~\cite{ganai2026rnbencore}
  & 0.25 & 0.47 & 0.83 & 0.52
  & 0.04 & 0.18 & 0.46 & 0.23
  & 2349 & 2275 & 1.00$\times$ & 1.00$\times$
  & Qwen3-VL-4B & -- \\
R\&B-EnCoRe + Trailblazer
  & 0.26 & 0.48 & 0.83 & 0.53
  & 0.07 & 0.18 & 0.45 & 0.24
  & 862 & 788 & \textbf{2.73$\times$} & \textbf{2.89$\times$}
  & Qwen3-VL-4B & \textbf{$1.85\tilde{m}$} \\
\bottomrule
\end{tabular}%
}
\end{table*}

\subsection{Parallel Verification and Geometric Prefix Acceptance}
\label{sec:verification}

As shown in Figure~\ref{fig:overview}(b), we encode the proposed trajectory into the target's native action tokens:
\begin{equation}
a^{d}_{1:N}
=
\mathrm{Enc}(\mathrm{traj}_{d}),
\label{eq:draft_encoding}
\end{equation}
where $N$ is the token sequence length. Since a waypoint may span multiple tokens, token positions and waypoint indices are tracked separately.

The frozen target evaluates the candidates in one causal forward pass, reusing the cached context $C$, including any required reasoning prefix. Each prediction is conditioned on this context and the preceding draft tokens:
\begin{equation}
a_j^{v}
=
\arg\max_{a}
p_{\theta}(a\mid C,a^{d}_{<j}),
\quad j=1,\ldots,N.
\label{eq:parallel_prediction}
\end{equation}
Here, $\arg\max$ selects the highest-probability (Top-1) token. The first prediction comes from the target output immediately preceding the draft; subsequent predictions come from the output after the preceding draft token.

We decode the aligned predictions into waypoint estimates:
\begin{equation}
\mathrm{traj}_{v}
=
\mathrm{Dec}(a^{v}_{1:N}).
\label{eq:verification_decoding}
\end{equation}
These draft-conditioned estimates provide the acceptance reference and differ from the independently generated teacher trajectory $\mathrm{traj}_{t}$ used for training.

Geometric acceptance requires draft–verification deviations in the ego frame to satisfy both longitudinal and lateral bounds (Figure~\ref{fig:overview}(c)):
\begin{equation}
|x_i^d-x_i^v|\leq\tau_x,
\qquad
|y_i^d-y_i^v|\leq\tau_y.
\label{eq:geometric_acceptance}
\end{equation}
We check waypoints chronologically until the first tolerance violation or invalid decoded estimate, yielding prefix length $\ell$ and acceptance rate $\alpha=\ell/H$. In the example, waypoint 4 fails, leaving waypoints 1--3 as the accepted prefix.

Stopping respects causal dependencies, since later estimates depend on rejected draft content. Accepted coordinates come from $\mathrm{traj}_d$; $\mathrm{traj}_v$ serves only as the comparison reference. Encoding, parallel evaluation, coordinate conversion, and prefix checking constitute $T_v$.

\begin{figure}
    \centering
    \includegraphics[width=0.9\linewidth, trim=0cm 0cm 0cm 0cm, clip]{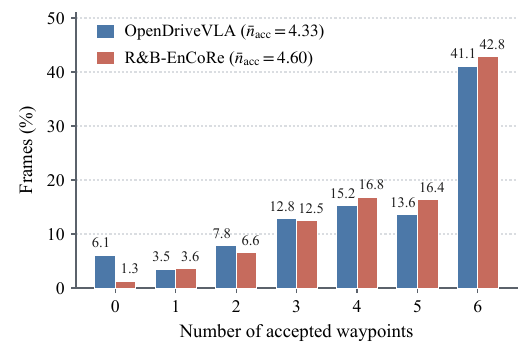}
    \vspace{-0.5cm}
    \caption{Distribution of accepted draft-prefix lengths on nuScenes validation frames.}
\label{fig:acc_show}
\end{figure}

\subsection{Target Continuation from the Accepted Prefix}
\label{sec:continuation}

After geometric acceptance, the target completes the remaining trajectory, as shown in Figure~\ref{fig:overview}(c). Let $b_{\ell}$ denote the last action-token position of the accepted prefix, with $b_0=0$. We retain the original draft tokens $a^d_{1:b_{\ell}}$ and discard the remainder. This boundary falls at a complete waypoint, ensuring that the first rejected waypoint is regenerated from its first token.

The verification KV cache is trimmed to retain the context $C$ and entries for the accepted draft tokens. Causal attention ensures that these entries remain valid after later entries are discarded, keeping the cache consistent with the retained sequence.

The frozen target generates the suffix $a^r$ autoregressively using Top-1 decoding, conditioned on the cached context, accepted prefix, and generated tokens. The completed sequence yields
\begin{equation}
\mathrm{Dec}\left(a^d_{1:b_{\ell}}\oplus a^r\right)
=
\mathrm{traj}_{s}
\xrightarrow{\mathrm{evaluation}}
\left(T_s,\mathrm{L2}_s\right),
\label{eq:final_trajectory}
\end{equation}
where $\oplus$ denotes concatenation, and $(T_s,\mathrm{L2}_s)$ measures end-to-end latency and final trajectory error. When $\ell=0$, generation resumes from the pre-draft context; when $\ell=H$, all waypoints are retained without further generation.

A single verification stage precedes target continuation. Reusing accepted tokens and cached states reduces serial work in $T_r$, while planning quality is evaluated on $\mathrm{traj}_s$.

\section{Evaluations}

\subsection{Experimental Setup}
\label{sec:experimental_setup}

\subsubsection{Models and Dataset}
We evaluate OpenDriveVLA-0.5B~\cite{zhou2025opendrivevla} and the Qwen3-VL-4B autonomous-driving policy trained with R\&B-EnCoRe~\cite{ganai2026rnbencore} on nuScenes~\cite{nuscenes}. We refer to the latter as R\&B-EnCoRe and evaluate its trajectory-only configuration. Both targets remain frozen.
\subsubsection{Evaluation Metrics}
We report waypoint L2 error against ground truth, collision rate, and end-to-end inference latency. Lower values are better for all three metrics. Decoding latency excludes prefill and includes drafting, verification, and target continuation: $T_d+T_v+T_r$. Speedups are computed from unrounded measurements.
\subsubsection{Draft Training}
Each VLA uses a separate draft head trained on the nuScenes training split. Only the draft head is optimized; the target remains frozen. Each draft head uses an ego-state encoder ($16\rightarrow96\rightarrow96$), a two-layer kinematic MLP, and a three-layer residual MLP; $\tau_x$ is 0.3m, and $\tau_y$ is 0.5m.
\subsubsection{Implementation Details}
Experiments run on four NVIDIA L20 GPUs with 48\,GB memory each.
\subsection{Main Results}
\label{sec:main_results}

Table~\ref{tab:main-nusc} reports planning performance, latency, and draft-head size. Trailblazer achieves $2.17\times$ and $2.89\times$ decoding speedups on OpenDriveVLA and R\&B-EnCoRe, with end-to-end speedups of $1.65\times$ and $2.73\times$, respectively. Average L2 changes from $0.35$ to $0.37$\,m for OpenDriveVLA and from $0.52$ to $0.53$\,m for R\&B-EnCoRe. Average collision rates increase by $0.02$ and $0.01$ percentage points. The additional draft heads contain $0.78$M and $1.85$M parameters, respectively.

The horizon-wise results show small planning differences. OpenDriveVLA's L2 gap decreases from $0.03$\,m at $1$\,s to $0.02$ and $0.01$\,m at $2$ and $3$\,s. R\&B-EnCoRe has a $0.02$\,m gap at $1$\,s and matches the target's reported L2 at $2$ and $3$\,s; its $3$\,s collision rate changes from $0.46\%$ to $0.45\%$. These results support accelerating the evaluated targets with limited changes in planning metrics, without implying identical trajectories or uniformly improved collision rates.

\begin{table}[t]
\centering
\caption{Ablation of the frozen VLA, one-shot draft, and Trailblazer}
\label{tab:ablation}
\small
\setlength{\tabcolsep}{10pt}
\resizebox{0.5\textwidth}{!}{%
\begin{tabular}{l|ccc ccc}
\toprule
\multirow{2}{*}{Method} & \multicolumn{3}{c}{L2 (m) $\downarrow$} & \multicolumn{3}{c}{Col.\ (\%) $\downarrow$} \\
\cmidrule(lr){2-4} \cmidrule(lr){5-7}
& 1s & 2s & 3s & 1s & 2s & 3s \\
\midrule
\multicolumn{7}{l}{\textit{OpenDriveVLA}} \\
Target only    & 0.15 & 0.32 & 0.57 & 0.02 & 0.08 & 0.27 \\
Draft only      & 0.21 & 0.70 & 1.04 & 0.45 & 0.57 & 0.69 \\
Trailblazer     & 0.18 & 0.34 & 0.58 & 0.05 & 0.09 & 0.28 \\
\midrule
\multicolumn{7}{l}
{\textit{R\&B-EnCoRe}} \\
Target only    & 0.23 & 0.46 & 0.81 & 0.07 & 0.25 & 0.57 \\
Draft only      & 0.30 & 0.61 & 1.08 & 0.03& 0.14 & 0.58 \\
Trailblazer     & 0.24 & 0.48 & 0.83 & 0.11 & 0.277 & 0.58 \\
\bottomrule
\end{tabular}
}
\end{table}
\begin{table}[t]
\centering
\caption{Wall-clock breakdown (ms) of the original VLA vs. Trailblazer}
\label{tab:latency_breakdown}
\small
\setlength{\tabcolsep}{7pt}
\renewcommand{\arraystretch}{1.12}
\resizebox{0.5\textwidth}{!}{%
\begin{tabular}{@{}l|lrrrrr@{}}
\toprule
Model & Method & Prefill & Draft & Verify & AR/Tail & Total \\
\midrule
\multirow{2}{*}{OpenDriveVLA}
  & Orig.
  & 446.00 & --- & ---
  & 1193.95 & 1639.95 \\
  & Ours
  & 446.00 & 1.04 & 23.20
  & 525.42 & 995.66 \\
\midrule
\multirow{2}{*}{R\&B-EnCoRe}
  & Orig.
  & 74.16 & --- & ---
  & 2274.64 & 2348.80 \\
  & Ours
  & 74.16 & 1.08 & 42.67
  & 744.03 & 861.94 \\
\bottomrule
\end{tabular}
}
\end{table}

\subsection{Planning and Efficiency Analysis}

\subsubsection{Waypoint Acceptance}
Figure~\ref{fig:acc_show} reports the accepted prefix-length distribution. Trailblazer accepts an average of $4.33$ and $4.60$ of the six waypoints for OpenDriveVLA and R\&B-EnCoRe, respectively. Summing the displayed bins, at least four consecutive waypoints are accepted in approximately $69.9\%$ and $76.0\%$ of frames. Full acceptance occurs in $41.1\%$ and $42.8\%$. Further inspection suggests that many fully accepted cases involve straight-line driving, where near-term motion is well approximated by extrapolation from the current vehicle speed and heading. These ego-motion cues provide a strong prior for the draft, enabling all six predicted waypoints to satisfy the geometric acceptance bounds relative to the target's verification estimates. This observation helps explain the substantial proportion of fully accepted trajectories and highlights the benefit of exploiting predictable vehicle motion for drafting. Thus, a single verification pass often retains a substantial prefix, while target continuation is still needed in more than half of the frames for both models.

\subsubsection{Draft and Final Planning Quality}
Table~\ref{tab:ablation} compares the frozen OpenDriveVLA target, standalone draft, and complete Trailblazer pipeline. At $3$\,s, verification and continuation reduce the draft's L2 error from $1.04$ to $0.58$\,m and collision rate from $0.69\%$ to $0.28\%$, approaching the target's $0.57$\,m and $0.27\%$. The draft therefore serves as an inexpensive proposal, while the frozen target substantially narrows the gap in final planning quality.

\subsubsection{Latency Breakdown}
Table~\ref{tab:latency_breakdown} shows that drafting and parallel verification introduce little overhead relative to autoregressive decoding. Reusing accepted prefixes substantially reduces serial generation, with the saved decoding time outweighing the additional drafting and verification costs. Target continuation nevertheless remains the dominant decoding expense, indicating that residual latency mainly comes from generating unaccepted suffixes. Prefill remains unchanged because Trailblazer reuses the target's existing context, so this fixed cost limits end-to-end acceleration. This limitation is more pronounced for OpenDriveVLA, whose prefill occupies a larger share of baseline latency. R\&B-EnCoRe benefits from both a smaller prefill fraction and a greater proportional reduction in decoding time, yielding a larger end-to-end speedup.

\begin{figure}[t]
  \centering
  \includegraphics[width=0.5\textwidth, trim=0cm 0cm 7cm 0cm, clip ]{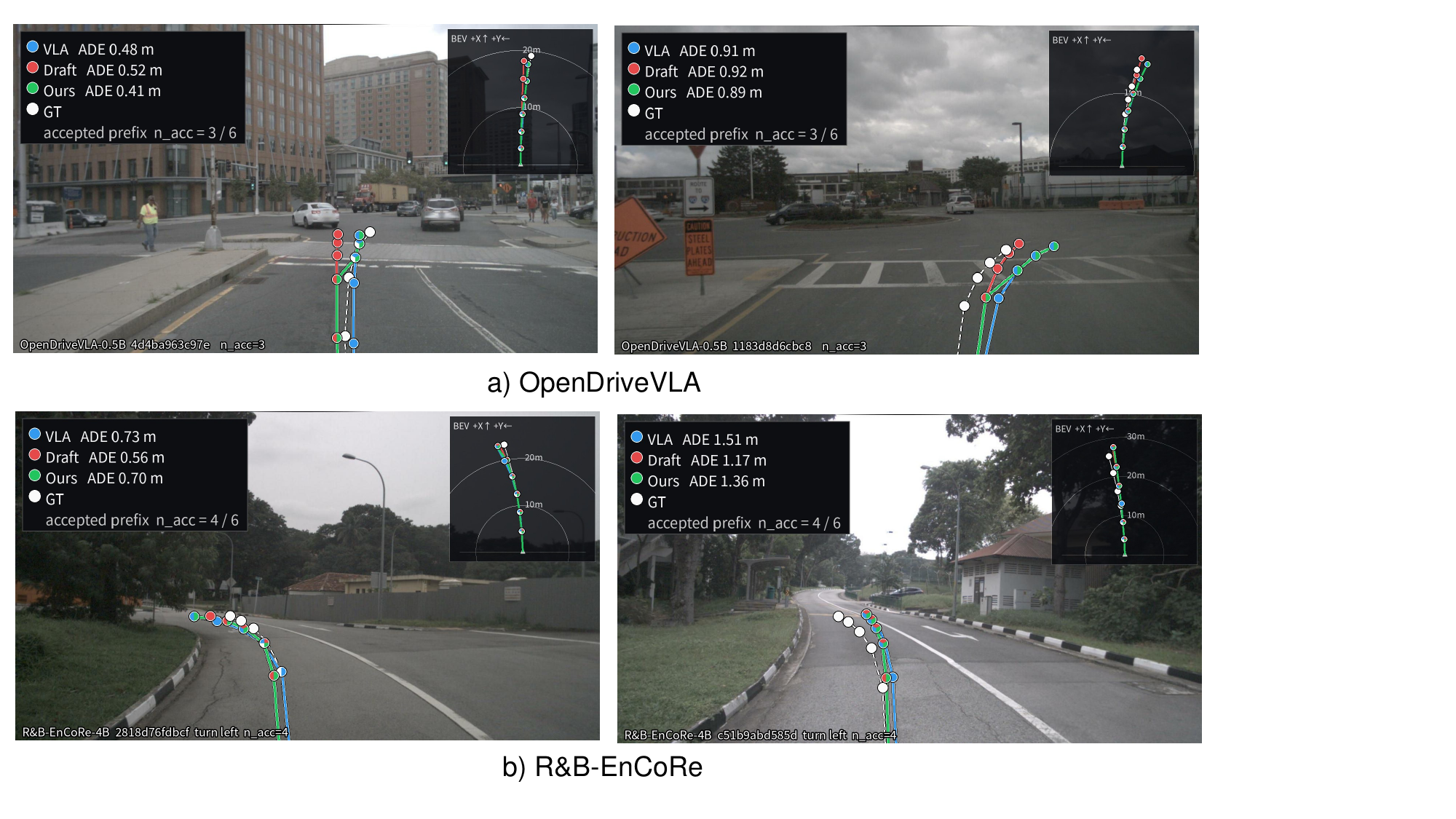}
\vspace{-30px}
\caption{Qualitative trajectory comparisons for (a) OpenDriveVLA and (b) R\&B-EnCoRe in straight-driving and turning scenes.}
\label{fig:qualitative}

  \label{fig:vis}
\end{figure}

\subsection{Qualitative Results}

Figure~\ref{fig:vis} compares trajectories from the original VLA, the draft head, and Trailblazer in straight-driving and turning scenes. Trailblazer retains the first three draft waypoints for OpenDriveVLA and the first four for R\&B-EnCoRe, then uses the frozen target to complete the remaining trajectory. In these examples, Trailblazer reduces ADE from 0.48 to 0.41\,m and from 0.91 to 0.89\,m for OpenDriveVLA, and from 0.73 to 0.70\,m and from 1.51 to 1.36\,m for R\&B-EnCoRe. Notably, the standalone draft achieves lower ADE than the completed trajectory in both R\&B-EnCoRe examples, illustrating that prefix acceptance measures agreement with the target rather than proximity to ground truth. These examples show how draft-prefix reuse and target continuation produce trajectories close to the original planner.

\section{Conclusion}
This paper proposes Trailblazer, which achieves substantial inference acceleration by integrating a lightweight proposal mechanism into an existing VLA, while retaining the pretrained target for verification and subsequent planning. By reusing multimodal prefill features and comparing proposals in a common geometric space, the framework accommodates different autoregressive backbones and native action representations without retraining the target or redesigning its action tokenizer. This modular design provides a practical path to extending speculative acceleration across a broader range of autoregressive driving VLAs. Experiments on R\&B-EnCoRe and OpenDriveVLA demonstrate over $2\times$ decoding speedup while maintaining trajectory quality and collision rates close to the original models. These results highlight the value of allocating computation according to prediction difficulty: inexpensive proposals advance predictable trajectory prefixes, while the full target retains responsibility for verification and subsequent planning.
\section{Content Generated by AI}
Codex was used solely as a general-purpose aid for editing and debugging.

\end{document}